\documentclass[conference]{IEEEtran}
\IEEEoverridecommandlockouts

\usepackage{amsmath}
\usepackage{amssymb}

\usepackage[table]{xcolor}

\usepackage{tikz}
\usepackage{array}
\usepackage{framed, color}
\usepackage[normalem]{ulem}
\usepackage{cancel}
\usepackage{overpic}
\usepackage[footnotesize]{caption}
\usepackage[font+=footnotesize]{subcaption}
\usepackage[nodisplayskipstretch]{setspace}
\usepackage{mathptmx}
\usepackage{url}
\usepackage{upgreek}
\usepackage{float}
\usepackage{booktabs}
\usepackage{courier}
\usepackage[hidelinks]{hyperref}
\usepackage{nicefrac}
\usepackage{xcolor}
\usepackage{mdframed}
\usepackage{cleveref}
\usepackage{blindtext}
\usepackage{stfloats}

\usepackage{tabularx}
\newcommand\tabxFontSize{\footnotesize}
\newcolumntype{L}{>{\raggedright\arraybackslash\tabxFontSize}X}
\newcolumntype{R}{>{\raggedleft\arraybackslash\tabxFontSize}X}
\newcolumntype{C}{>{\centering\arraybackslash\tabxFontSize}X}
\newcolumntype{a}{>{\tabxFontSize}l}
\newcolumntype{s}{>{\tabxFontSize}c}
\newcolumntype{d}{>{\tabxFontSize}r}

\definecolor{colorKAMODeepNight}{HTML}{003169}
\definecolor{colorKAMODarkBlue}{HTML}{0F4176}
\definecolor{colorKAMOBlue}{HTML}{147BBD}
\definecolor{colorKAMOLightBlue}{HTML}{66AED4}
\definecolor{colorKAMOPaleBlue}{HTML}{AACDE0}
\definecolor{colorKAMOGreen}{HTML}{97BF20}
\definecolor{colorKAMOLightGreen}{HTML}{BCD56F}

\usepackage{listings} 
\colorlet{delim}{colorKAMOBlue}
\colorlet{numb}{colorKAMOBlue}
\colorlet{string}{colorKAMODarkBlue}

\lstdefinelanguage{json}{
    postbreak=\raisebox{0ex}[0ex][0ex]{\ensuremath{\color{gray}\hookrightarrow\space}},
    breakatwhitespace=true,
    morestring=[b]",
    stringstyle=\color{string},
    morecomment=[s]{\ \ "}{"},
    literate=
     *{0}{{{\color{numb}0}}}{1}
      {1}{{{\color{numb}1}}}{1}
      {2}{{{\color{numb}2}}}{1}
      {3}{{{\color{numb}3}}}{1}
      {4}{{{\color{numb}4}}}{1}
      {5}{{{\color{numb}5}}}{1}
      {6}{{{\color{numb}6}}}{1}
      {7}{{{\color{numb}7}}}{1}
      {8}{{{\color{numb}8}}}{1}
      {9}{{{\color{numb}9}}}{1}
      {\{}{{{\color{delim}{\{}}}}{1}
      {\}}{{{\color{delim}{\}}}}}{1}
      {[}{{{\color{delim}{[}}}}{1}
      {]}{{{\color{delim}{]}}}}{1},
}

\usepackage{multirow}

\DeclareMathOperator{\coloneqq}{\raisebox{0.025em}{:}\hspace{-0.25em}=}

\crefname{figure}{Fig.}{Figs.}
\Crefname{figure}{Fig.}{Figs.}

\crefname{table}{Tab.}{Tabs.}
\Crefname{table}{Tab.}{Tabs.}

\crefname{equation}{Eq.}{Eqs.}
\Crefname{equation}{Eq.}{Eqs.}

\crefname{section}{Sec.}{Secs.}
\Crefname{section}{Sec.}{Secs.}

\crefname{subsection}{Sec.}{Secs.}
\Crefname{subsection}{Sec.}{Secs.}

\usepackage{kamomargins}
\kamoInit{}
\kamoSetMargins{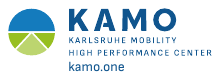}
\kamoSetIEEEFoot{2026}
\kamoSetIEEEHead{U. Zeltmann, B. Leferink, R. Herzog, T. Plöger, G. Wilkes, M. Kagerbauer, J. Beyerer, \& J. Ziehn. Machine Learning-Based Prediction of MaaS Availabilities for Sustainable, Intermodal Mobility (2026, October). 12th IEEE International Smart Cities Conference (ISC2).}{}

\title{Machine Learning-Based Prediction of MaaS Availabilities for Sustainable, Intermodal Mobility
\thanks{The DAKIMO research and development project (\href{https://www.kamo.one/dakimo/}{kamo.one/dakimo/}) was funded by the German Federal Ministry of Research, Technology and Space (BMFTR) as part of the program ``Future of Value Creation---Research on Production, Services, and Work'', and managed by the Project Management Agency Karlsruhe (PTKA), and conducted within the scope of the KAMO: Karlsruhe Mobility High Performance Center (\href{https://www.kamo.one/}{\color{black}{www.kamo.one}}). The authors are responsible for the content of this publication.}
}

\definecolor{fraunhoferLightBlue}{HTML}{CCDEE5}

\author{%
\IEEEauthorblockN{U. Zeltmann\IEEEauthorrefmark{1}, B. Leferink\IEEEauthorrefmark{2}, R. Herzog\IEEEauthorrefmark{1 }, T. Plöger\IEEEauthorrefmark{2}, G. Wilkes\IEEEauthorrefmark{3}, M. Kagerbauer\IEEEauthorrefmark{3}, J. Beyerer\IEEEauthorrefmark{1}\IEEEauthorrefmark{4}, and J. Ziehn\IEEEauthorrefmark{1}}
\IEEEauthorblockA{\small\IEEEauthorrefmark{1}Fraunhofer IOSB, Fraunhoferstr. 1, 76131 Karlsruhe, Germany\\
Email: \{uwe.zeltmann, reinhard.herzog, jens.ziehn\}@iosb.fraunhofer.de}
\IEEEauthorblockA{\small\IEEEauthorrefmark{2}raumobil GmbH, Auer Str. 19, 76227 Karlsruhe, Germany\\
Email: \{b.leferink, t.ploeger\}@raumobil.com}
\IEEEauthorblockA{\small\IEEEauthorrefmark{3}Karlsruhe Institute of Technology (KIT), Institute for Transport Studies (IfV), Otto-Ammann-Pl. 9, 76131 Karlsruhe, Germany\\
Email: \{gabriel.wilkes, martin.kagerbauer\}@kit.edu}
\IEEEauthorblockA{\small\IEEEauthorrefmark{4}Karlsruhe Institute of Technology (KIT), Vision and Fusion Laboratory (IES), 
Vincenz-Prießnitz-Straße 3, 76131 Karlsruhe, Germany}
}

\renewcommand{\baselinestretch}{0.97} 
\begin{document}

\maketitle

\begin{abstract}
This paper presents an approach to scalable machine learning (ML)-based data fusion and prediction of shared mobility, and its use in intermodal trip planning, to achieve highly reliable routing for sustainable, intermodal mobility options. The developed ML model is able to predict the availability of shared mobility vehicles in a mobility as a service (MaaS) setting, at fine spatial and temporal resolutions to within one or several meters of walking distance. This detailed prediction enables the use in intermodal trip planning, which combines trips between shared vehicles (bikes, e-scooters) and classical means of public transportation, such as buses, trams and trains. For these combinations, the predicted availability of a shared vehicle at downstream legs of the trip is a crucial component in finding reliable combinations.

The paper presents the findings of the practical implementation of a system using real available data in the city of Karlsruhe, using this data for ML-based predictions, and using these predictions in intermodal trip planning in the mobile KVV.regiomove routing app. It shows how these ML-based predictions can be trained in a scalable way that enables use by a wide range of operators, how these predictions can be used in intermodal trip planners, and how the GBFS data standard was extended to enable communicating such predictions. Finally, we present the results of a large-scale study on how ML-based predictions can support  convenience in the use of intermodal mobility, showing a high overall acceptance of the developed intermodal routing across different user groups.
\end{abstract}


\section{Introduction}\label{sec:introduction}

\IEEEPARstart{M}{obility} is undergoing a fundamental transformation, including electrification, automation, and wireless connectivity, new concepts for the design of the mobility space, new mobility and logistics services, and new mobile applications. Many of these factors are facilitated or enabled by artificial intelligence (AI) and offer significant opportunities for a future mobility that is both individual and highly available, as well as economical, sustainable, and ecological. At the same time, however, this development also brings about considerable complexity of options. Only if this complexity is made manageable for everyday users---so that services integrate seamlessly and easily with everyday life---will it be possible to truly leverage the potential of these developments.

One particular example of this is the private car. Even though owning a car is by no means the ideal solution for every door-to-door journey, for most people it better meets their requirements in terms of individuality, predictability, availability, and comfort than alternative modes of transport---and is therefore, for many, the standard mode of transportation not only in rural areas, where there are often few suitable alternatives, but also in urban areas with strong mobility options. For car owners, it is usually clear and predictable how they will get to their destination and what steps and effort are involved---even if the route is completely new.

Intermodal connections (such as the combination of public transportation, mobility as a Service (MaaS), shared vehicles, personal bicycles, or e-scooters \emph{along a single trip} \cite{crainic2007intermodal}) are generally---where available---significantly more sustainable and flexible in terms of operation, maintenance, and fleet upgrades with new technologies. However, if these are to become a serious alternative to individually-owned cars as the ``default means of transport,'' their use must be at least as easy and accessible. Recent developments in artificial intelligence (AI) and machine learning (ML) have enabled new solutions to solve this challenge in a generic way. However, their use faces considerable challenges. In Europe, the GDPR \cite{gdpr} imposes high requirements on the acquisition, sharing, and use of personally-identifiable information (PII), which must be especially observed in any data-driven application such as ML. In addition to this, the European AI Act \cite{aia} regulates the use of AI, especially for high-risk applications, including the management of critical infrastructure and mobility. Furthermore, many prominent models in AI and ML provide remarkable results that even surpass human capabilities (see \cite{cirecsan2015multi} for a pivotal result including mobility applications), yet require computational resources for operation and---in particular---training that not only preclude the independent use for smaller players, but also have a notable environmental impact, especially due to their universality and ubiquity.


The goal of the presented work was to demonstrate that AI-based fusion of heterogeneous data sources can enable a wide range of services and applications that reduce the complexity of intermodal mobility and facilitate its use and operation. To this end, a lightweight, scalable ML-based system was developed and deployed in the city of Karlsruhe, Germany, and evaluated to determine its practical suitability. The main scope of the ML-based system is to predict the availability of shared vehicles at city scale and at high temporal and spatial resolution; and provide these predicted availabilities to intermodal trip planning via a standardized interface. Based on this, intermodal trip planning can combine legs of trips that feature high probabilities of availability, assuring that users can rely on predicted connections even in highly-dynamic sharing environments.

This system was designed and implemented in practice on the application of intermodal routing including shared bikes and e-scooters, buses, trams and trains in the city of Karlsruhe, with interfaces introduced into the GBFS standard. The acceptance of the prediction and the effect on the acceptance and expected use of intermodal mobility was evaluated in a study over $n=1\,199$ persons. This paper outlines the key developments and results, and presents findings relating to data availability, scalable machine learning developments, human--AI interfacing and acceptance for AI-based mobility recommendations and intermodal mobility.

\subsection{State of the Art}\label{sec:sota}

Acceptance and design considerations for introducing multimodal and intermodal transportation into urban areas have been the subject of considerable international research and studies \cite{friedrich2017modeling,willing2017intermodal,gebhardt2016intermodal}, including the management perspective \cite{tzamourani2023exploring} and logistics services \cite{monios2015using}, the use of forecasting and digitalization \cite{luo2016revenue,vural2020can} to improve services and revenue perspectives, and effects on acceptance and users' choices \cite{dacko2014upgrading,bkak2024effect}. In \cite{stoilova2017study} a systematic analysis of influencing factors is provided.

The prediction of shared mobility systems has been considered in \cite{singhvi2015predicting} with a usage prediction for New York on a larger and coarser scale for fixed bike stations (or ``docked'' bikes), and in particular with a focus on novel deep-learning-based systems in various approaches, where \cite{jiang2022bike} presents an overview of approaches and datasets for docked and for free-floating or ``dockless'' bikes, such as \cite{tekouabou2021intelligent,yi2019rebalancing,cao2020analysis}. As an example, \cite{pan2019predicting} presents an approach to using recurrent neural networks for this task; \cite{jiang2022bike} presents a taxonomy of such prediction models across docked and dockless applications.


The use of sustainable mobility management and digital tools has also been at the focus of the German projects MIAAS (Mobility Intelligence as a Service) and OMI (Open Mobility Infrastructure) conducted in parallel to the presented work.


\subsection{Scope and Structure}

The paper is structured as follows: \cref{sec:prediction} presents the design principles and implementation of the machine learning-based prediction model for shared mobility availabilities. \cref{sec:app} explains how to use such data in intermodal trip planning both on a technical level, and concerning aspects of user interface design in mobile applications. \cref{sec:standardization} explains the extension of the GBFS standard to include predicted availabilities and the development of a reference implementation. \cref{sec:study} presents the results of the study on acceptance of the feature and the expected impact on intermodal mobility use. And \cref{sec:conclusions} draws the key conclusions and provides an outlook on the next important steps towards achieving highly accepted, sustainable, intermodal mobility.

\section{ML-Based Prediction for MaaS Availabilities}\label{sec:prediction}

\begin{figure*}
    \includegraphics[]{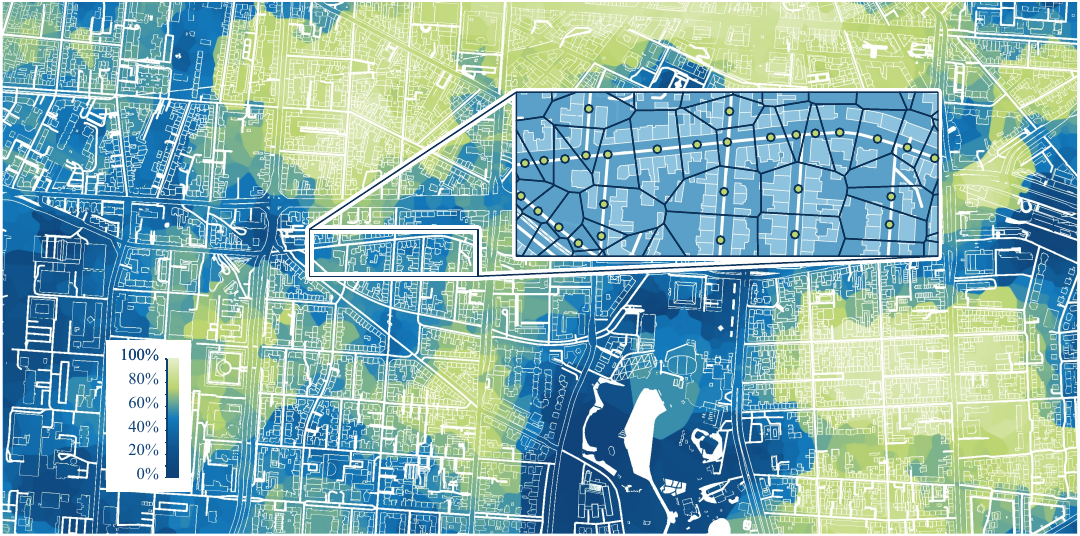}
    \caption{Availability probability of rental bikes depending on location at a fixed point in time in the city of Karlsruhe. The zoo is located in the bottom center. The zoomed-in region between Gartenstr. and Mathystr. shows the partition induced by a Voronoi diagram with reference nodes on pedestrian paths.}
    \label{fig:prediction-results}
\end{figure*}

\begin{figure}
    \includegraphics[]{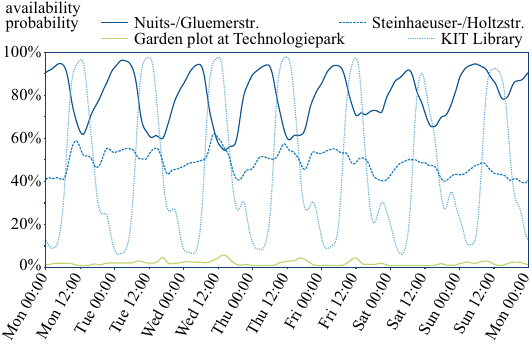}
    \caption{Availability probability of rental bikes depending on the time of week at four fixed locations in Karlsruhe.}
    \label{fig:prediction-results-2}
\end{figure}


\subsection{Problem Statement}
\label{sec:prognose_leihfahrrad:Problemstellung}

Vehicle-sharing systems in free-floating mode allow customers to park shared vehicles at arbitrary locations within the provider’s operating area. The ML system documented in this work is designed to answer the following question:

\vspace{0.5\baselineskip}
\emph{Let a walking distance $\delta$, a location $x$, and a time instant $t$ be given. What is the probability that at time $t$ at least one available shared vehicle can be reached from $x$ via a walking route of length at most $\delta$?}
\vspace{0.5\baselineskip}

In the following, we highlight some aspects of our technical solution to this problem. A broader conceptual discussion and formal derivation are left to a dedicated publication.

\subsection{Time Measurement}
\label{sec:prognose_leihfahrrad:Zeitmessung}

We represent a point in time by an element of a real interval $[t_0,t_1]$ with unit second, where $t_0$ and $t_1$ denote appropriate points in time in the past and the future, respectively.

Furthermore, we introduce the map $\omega:[t_0,t_1]\to[0,7)$, which identifies the pair of weekday and time of day of a point in time with an element of the real interval $[0,7)$. We call such an element a \emph{week time point}. 

\subsection{Distance Estimation}
\label{sec:prognose_leihfahrrad:Distanzschätzung}

To estimate the walking distance between two spatial points, we make use of the pedestrian paths recorded in OpenStreetMap (OSM). In the OSM data model, a path is represented as a finite sequence of nodes, each of which is characterized by a pair of longitude and latitude in the WGS~84 reference system, with degrees as the unit. Accordingly, we represent the operating area of the shared vehicle provider by a set $D\subseteq[-180,180]\times[-90,90]$. For simplicity, we assume the existence of a UTM zone $T\subseteq[-180,180]\times[-90,90]$ such that $D\subseteq T$. By $g(x,y)$, we denote the Euclidean distance in meters between the images of two points $x,y\in T$ under a transverse Mercator projection into the Cartesian plane.

Let $x_0,\dots,x_{l-1}$ be an enumeration of the set of nodes of the graph of pedestrian paths within $D$. We then construct a Voronoi diagram (as shown in \cref{fig:prediction-results}) with these nodes as reference points by defining
\[
\tilde z_{x_j}\coloneqq\left\{y\in D\,\middle|\;\forall i\in\{0,\dots,l-1\}:g(y,x_j)\leq g(y,x_i)\right\}.
\]
In order to obtain a (disjoint) partition of $D$, we proceed by defining the \emph{walk cells}
\begin{equation}\label{eq:prediction:z_x}\textstyle
z_{x_j}\coloneqq\tilde z_{x_j}\setminus\bigcup_{k<j} \tilde z_{x_k}\,,\qquad j\in\{0,\dots,l-1\}\,.
\end{equation}
The set of all walk cells is denoted by $Z$.

For any pair of nodes $x_i$ and $x_j$, we approximate the walking distance between some $x\in z_{x_i}$ and some $y\in z_{x_j}$ by the pseudometric $d$ on $D$, defined as the shortest path length between $x_i$ and $x_j$ on the graph of pedestrian paths. Here, the length of a path segment between two adjacent nodes $u$ and $v$ is approximated by $g(u,v)$.

The accuracy of $d$ can be increased by refining the network of pedestrian paths. Conversely, disproportionate computational effort can be reduced by thinning out the pedestrian network in certain regions.

\subsection{Location Data}
\label{sec:prognose_leihfahrrad:Daten}

Many shared vehicle providers publish vehicle location data via a GBFS feed. At each time instant, it provides, among other information, the time of the last data collection and the longitude and latitude of all shared vehicles that were parked at that time. These data can be stored in a database.

Over time, the amount of collected data increases. If the prediction model to be developed is adapted to these data at regular intervals, one has to manage not just a single dataset but a whole collection of datasets. With
\begin{equation}\label{eq:prediction:M}
M\coloneqq[t_0,t_1]\times D\times\{1,2,\dots\}
\end{equation}
we define the set of all theoretically possible datasets by
\begin{equation}\label{eq:prediction:S}
\mathcal{S}\coloneqq\{S\subseteq M\;\mid\;\text{card}(S)<\infty\}\,.
\end{equation}
In essence, each dataset $S\in\mathcal{S}$ entering the prediction consists of a finite set of triples $(t,x,r)$, where $t$ is a time instant, $x$ is a location, and $r$ is the number of free shared vehicles recorded at that time at that location.

\subsection{Model}
\label{sec:prognose_leihfahrrad:Modell}

The answer to the question in \cref{sec:prognose_leihfahrrad:Problemstellung} is a function
\[
\psi:\;\mathcal{S}\to\left((0,\infty)\to\left(D\to\left([t_0,t_1]\to[0,1]\right)\right)\right)
\]
that maps a given dataset $S\in\mathcal{S}$, a maximum walking distance $\delta\in(0,\infty)$, a location $x\in D$, and a time instant $t\in[t_0,t_1]$ to the corresponding availability probability $\psi^S_\delta(x)(t)\in[0,1]$.

Due to the relationship between the pseudometric $d$ introduced in \cref{sec:prognose_leihfahrrad:Distanzschätzung} and the walk cells defined there, $\psi^S_\delta$ is constant on each walk cell. For an arbitrary $\zeta\in Z$, we set
\begin{equation}\label{eq:prediction:psi_instance}
\psi^S_\delta(x)(t)\coloneqq \frac{\gamma^S+\sum_{i=0}^{m-1}\alpha^S_{\delta,\zeta,i}\mu_i\left(\omega(t)\right)}{2\gamma^S+\sum_{i=0}^{m-1}\beta^S_{i}\mu_i\left(\omega(t)\right)}\,,\quad t\in[t_0,t_1]\,,\; x\in\zeta\,,
\end{equation}
with $\omega$ from \cref{sec:prognose_leihfahrrad:Zeitmessung}, $\mu_i:[0,7)\to\mathbb{R}$ introduced below, and parameters $\alpha^S_{\delta,\zeta,i},\,\beta^S_i,\,\gamma^S\in\mathbb{R}$ to be fitted to the data.

\subsection{Basis Functions}
\label{sec:prognose_leihfahrrad:Basisfunktionen}

The functions $\mu_i$ in \eqref{eq:prediction:psi_instance} are defined as follows. Let $m\in\{1,2,\dots\}$ and $h\coloneqq 7/m$. Using the Cox--de Boor recursion formula \cite{deboor2001applied}, we define for $p\in\{0,1,\dots\}$ and $i\in\mathbb{Z}$ the basis splines $B_{i,p}$:
\begin{align*}
B_{i,0}(\tau)\coloneqq&\begin{cases}1\,,\quad \tau\in[ih,(i+1)h)\,, \\0\,,\quad \tau\in\mathbb{R}\setminus [ih,(i+1)h)\,,\end{cases}\\
B_{i,p}(\tau)\coloneqq&\frac{\tau-ih}{ph} B_{i,p-1}(\tau)
+ \frac{(i+p+1)h-\tau}{ph} B_{i+1,p-1}(\tau)\,,\\
&\hspace{8em}\tau\in\mathbb{R}\,,\quad p\in\{1,2,\dots\}\,.
\end{align*}
A basis of periodically continuable splines of fixed order $p+1$ on the interval $[0,7)$ is then obtained via
\[\textstyle
\mu_i(\tau)\coloneqq\sum_{k\in\mathbb{Z}} B_{i+mk,p}(\tau)\,,\quad \tau\in[0,7)\,,\quad i\in\{0,\dots,m-1\}\,,
\]
where, for fixed $\tau$, only finitely many summands on the right-hand side are nonzero.

\subsection{Estimation of the Coefficients}
\label{sec:prognose_leihfahrrad:Schätzung_der_Koeffizienten}

In this section, we describe how the coefficients $\alpha^S_{\delta,\zeta,i}$, $\beta^S_i$, and $\gamma^S$ of the model \eqref{eq:prediction:psi_instance} are computed from a dataset $S\in\mathcal{S}$ as defined in \eqref{eq:prediction:S}.

For every $\delta>0$ and every walk cell $\zeta\in Z$, we define the union of neighboring walk cells at a distance of at most $\delta$ as
\[
U_{\delta,\zeta}\coloneqq\left\{y\in D\,\middle|\; d\left(\rho(\zeta),y\right)\leq \delta\right\},
\]
where $\rho(\zeta)$ denotes the reference node of $\zeta$ on the pedestrian path graph. We furthermore define the three projections $\pi_i((\sigma_1,\sigma_2,\sigma_3))\coloneqq \sigma_i$ for $(\sigma_1,\sigma_2,\sigma_3)\in M$, $i\in\{1,2,3\}$, with $M$ from \eqref{eq:prediction:M}. The number of available shared vehicles at measurement time $t\in \pi_1(S)$ in the neighborhood $U_{\delta,\zeta}$ of the walk cell $\zeta\in Z$ with radius $\delta>0$ is
\[\textstyle
\tilde\eta^S_{\delta,\zeta,t}\coloneqq\sum_{\sigma\in S\cap\pi_1^{-1}\left(\{t\}\right)\cap\pi_2^{-1}(U_{\delta,\zeta})}\pi_3(\sigma)\,.
\]

To answer the question of the mere availability of at least one shared vehicle, we reduce these time series using the indicator function $\iota:\{0,1,\dots\}\to\{0,1\}$, $\iota(n)\coloneqq 1-\delta_{0,n}$, defined by the Kronecker delta, to $\eta^S_{\delta,\zeta,t}\coloneqq\iota(\tilde\eta^S_{\delta,\zeta,t})$ for $t\in\pi_1(S)$, $\zeta\in Z$, and $\delta>0$.

We then compute the coefficients $\alpha^S_{\delta,\zeta,i}$ and $\beta^S_i$ as
\begin{equation}\label{eq:prediction:alpha_beta}
\begin{aligned}
\alpha^S_{\delta,\zeta,i}&\coloneqq\!\!\!\!\sum_{t\in\pi_1(S)}\!\!\eta^S_{\delta,\zeta,t}\,\mu_i\left(\omega(t)\right),\\
\beta^S_i&\coloneqq\!\!\!\!\sum_{t\in\pi_1(S)}\!\!\mu_i\left(\omega(t)\right),\; i\in\{0,...,m-1\}\,,\;\zeta\in Z\,,\;\delta>0\,.
\end{aligned}
\end{equation}

For $\gamma^S$ we can choose any real number greater than 0.

\subsection{Interpretation}
\label{sec:prognose_leihfahrrad:Interpretation}

A value $\psi^S_\delta(x)(t)$ in \eqref{eq:prediction:psi_instance} can be interpreted as conditional probability of the detection of a free bike at $x$ and $\omega(t)$ given that a measurement takes place there. With a look at \eqref{eq:prediction:alpha_beta}, the numerator can be interpreted as a kernel density estimator with a kernel of the form
\[\textstyle
\kappa_{s,k}(\tau,j)\coloneqq\frac1h\sum_{i=0}^{m-1}\mu_i(s)\mu_i(\tau)\delta_{kj}\,,\;\; s,\tau\in[0,7)\,,\;k,j\in\{0,1\}\,,
\]
and the denominator as its marginal distribution of $\tau$. If we consider the non-periodic version of $\kappa_{s,k}$, with $B_{i,p}$ instead of $\mu_i$, as a probability density, its marginal distribution of $\tau$ has mean $s$, provided $p>0$. Establishing this kernel density estimate by smoothing a Dirichlet process \cite{10.1214/aos/1176342360} having a uniform base measure with $\kappa$, we identify $\gamma^S$ as the Dirichlet prior precision divided by $2m$. Sums of $\kappa_{s,k}$ over arbitrary pairs $(s,k)$ are elements of the finite dimensional vector space spanned by functions $\mu_i\delta_{j\bullet}$. Hence, the complexity for evaluating $\psi^S_\delta$ does not increase with the cardinality of the data set $S$, which makes this method efficient.

\subsection{Online Learning}
\label{sec:prognose_leihfahrrad:Online-Learning}

The proposed method allows to adapt a trained model to new data without having to process the old data, that has already been used for training, again.

If two datasets $S_1,S_2\in\mathcal{S}$ are temporally disjoint, i.e., if $\pi_1(S_1)\cap\pi_1(S_2)=\emptyset$, then the coefficients corresponding to $S_1\cup S_2$ can be computed by adding the respective coefficients corresponding to $S_1$ and $S_2$, i.e., $\alpha^{S_1\cup S_2}_{\delta,\zeta,i}=\alpha^{S_1}_{\delta,\zeta,i} + \alpha^{S_2}_{\delta,\zeta,i}$ and $\beta^{S_1\cup S_2}_i=\beta^{S_1}_i+\beta^{S_2}_i$ for all $i,\zeta,\delta$.

In a typical application, $S_2$ continues the measurement series $S_1$ regularly in time without any gap. One can then assume that the sets $\pi_1(S_1)$ and $\pi_1(S_1\cup S_2)$ have similar point densities, so that the value $\gamma^{S_1}$ chosen for $S_1$ is also appropriate for $S_1\cup S_2$, and one may set $\gamma^{S_1\cup S_2}\coloneqq\gamma^{S_1}$.

\subsection{Practical Implementation and Results}
\label{sec:prognose_leihfahrrad:Praktische_Umsetzung_und_Ergebnisse}

We implemented a prototype of the algorithm documented in the preceding sections in the Python programming language based on data about the bike sharing service of Karlsruhe. To generate and process the walk cells defined in \eqref{eq:prediction:z_x}, we used a geographic information system together with various Python libraries. The predefined functionality of these tools required our implementation to deviate slightly from the method outlined in \cref{sec:prognose_leihfahrrad:Distanzschätzung}.

We used 13\,977 walk cells across the inner city of Karlsruhe and chose a maximum walking distance of 200\,m, i.e. $\delta=200$, a maximum polynomial degree of $p = 3$, and $m = 168$ knots. Furthermore, we chose $\gamma^S=58$, which is approximately the average number of measurement time points per week divided by $m$, where we had slightly less than one measurement per minute. The training has been organized in an online learning process by updating the model every two weeks with data $S$.

For each $\zeta\in Z$ we filtered $\{t\in[t_0,t_1]\mid (t,x,r)\in S,\, x\in \overline{U_{\delta,\zeta}}\}$ using GeoPandas, where the additional closure $\overline{\ \cdot\ }$ deviates from \cref{sec:prognose_leihfahrrad:Schätzung_der_Koeffizienten}. Then for each such $t$ we searched $j$ with $\omega(t)\in[jh,(j+1)h)$ from \cref{sec:prognose_leihfahrrad:Basisfunktionen} using recursive bisection. Finally, for all four $\mu_i$ consisting of a nonzero polynomial on this subinterval, we added $\mu_i(\omega(t))$ to $\alpha^S_{\delta,\zeta,i}$.

\Cref{fig:prediction-results,fig:prediction-results-2} display model values over time at four exemplary chosen walk cells denoted by $\zeta_1,\dots,\zeta_4$. They indicate a significant spatial and temporal variation in the predicted probabilities. In Nuits-/Gluemerstr. ($\zeta_1$), an available shared bike can be found at night with high probability, whereas during the day this is uncertain. At the KIT Library ($\zeta_2$), a free bike is very likely to be available around noon, while at night, the probability of availability is very low. For Steinhaeuser-/Holtzstr. ($\zeta_3$), the method provides hardly any information, since the availability probability is close to $1/2$ at all times. In contrast, the Garden plot at Technologiepark ($\zeta_4$) has high information content: almost certainly, no shared bike is available there.

\begin{figure}
    \centering
    \includegraphics[width=\columnwidth]{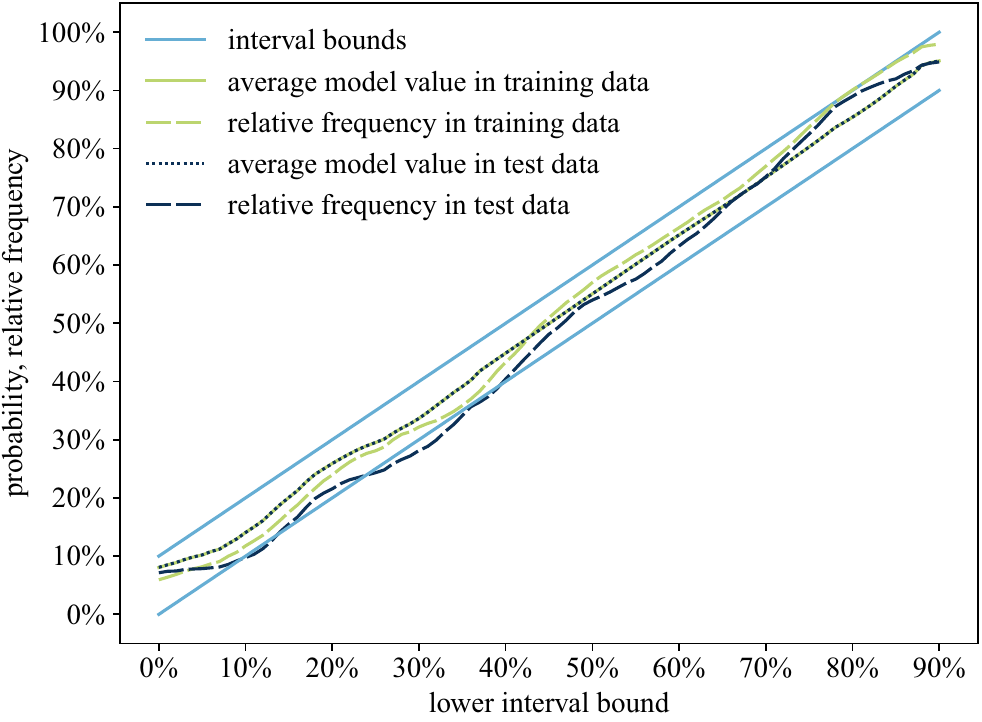}
    \caption{Model evaluation result at the KIT library: average model value and relative frequency of bike availability within $91$ data subsets, each of which is characterized by its time values being mapped by the model into an interval of length $10\%$. Results are shown for both training and test data.}
    \label{fig:evaluation-results-1}
\end{figure}

The following evaluation was done by training the model with a set $S_1$ of bike location data from 2023-02-20 to 2024-06-09 inclusive and testing it with a data set $S_2$ spanning the time interval from 2024-06-10 to 2025-06-09 inclusive. For $S\in\mathcal{S}$, $\zeta\in Z$, $x\in\zeta$, and $I\subseteq[0,1]$, the set of time points in the data to which the model assigns a probability value in $I$ is
\[
\Gamma^S_{\delta,\zeta}(I)\coloneqq\pi_1(S)\cap\omega^{-1}(\psi^S_\delta(x)^{-1}(I))\,.
\]
We compute the corresponding average model value $F^S_{\delta,\zeta}(I)$ and relative frequency of bike availability $f^S_{\delta,\zeta}(I)$ by substituting $u_t$ in the formula
\[\textstyle
\text{card}(\Gamma^S_{\delta,\zeta}(I))^{-1}%
\sum_{t\in\Gamma^S_{\delta,\zeta}(I)}u_t\,,
\]
by $\psi^S_\delta(x)(t)$ and $\eta^S_{\delta,\zeta,t}$, respectively. \Cref{fig:evaluation-results-1} plots the point sets
\[
\{(l0.01,\; v([l0.01,\; l0.01+0.1))\mid l\in\{0,\dots,90\}\}
\]
with $v=F^{S_k}_{200,\zeta_2}$ and $v=f^{S_k}_{200,\zeta_2}$ and with training data ($k=1$) and test data ($k=2$) at our example walk cell $\zeta_2$ near the KIT Library. The average model values in training and test data turn out to be almost equal. The model evaluation using training data shows that due to it's Bayesian nature, the model intentionally overestimates relative frequencies smaller than $1/2$ and underestimates those greater than $1/2$. In all considered data subsets the distance between the average model value and the relative frequency of bike availability is below $0.05$ and $0.06$ for training and test data, respectively.

\Cref{tab:evaluation-1} lists relative frequencies of bike availability rounded to two decimal places for all four example walk cells and $20$ disjoint probability intervals $I$ of length $0.05$. Where $\Gamma^{S_k}_{200,\zeta_j}(I)$ is empty, there is no result, and cells are left blank.

Some circumstances may introduce a systematic bias into our test setup. The training data spans a time interval of more than one year, twice including the season between February and June. Assuming that there might be seasonal effects in the data, this could cause some systematic bias. Furthermore, there are a few gaps in the data due to server crashes during data collection. The traffic situation might have changed from training to test time. We leave the theoretical or experimental optimization of the parameters of the model, such as for example the number and maximum polynomial degree of the basis functions, for future research.

\begin{table}[]
\setlength{\tabcolsep}{2pt}
\footnotesize
\caption{Relative frequencies (in \%) in training and test data subsets whose time value sets are model preimages of $20$ disjoint probability intervals of length $5$ at four fixed locations in Karls\-ruhe. Empty cells indicate missing occurrences.}
\label{tab:evaluation-1}
\begin{tabular}{@{}lllllllllllllllllllll@{}}
\toprule
min = & $0$ & $5$ & $10$ & $15$ & $20$ & $25$ & $30$ & $35$ & $40$ & $45$ & $50$ & $55$ & $60$ & $65$ & $70$ & $75$ & $80$ & $85$ & $90$ & $95$ \\\midrule
$\zeta_1$, $S_1$ &  &  &  &  &  &  &  &  &  &  & \cellcolor[HTML]{B1CF74}53 & \cellcolor[HTML]{A3C87A}57 & \cellcolor[HTML]{8FBD84}63 & \cellcolor[HTML]{81B68A}67 & \cellcolor[HTML]{6DAB94}73 & \cellcolor[HTML]{58A09D}79 & \cellcolor[HTML]{4797A5}84 & \cellcolor[HTML]{338CAE}90 & \cellcolor[HTML]{2585B5}94 &  \\
$\zeta_1$, $S_2$ &  &  &  &  &  &  &  &  &  &  & \cellcolor[HTML]{8FBD84}63 & \cellcolor[HTML]{8FBD84}63 & \cellcolor[HTML]{88B987}65 & \cellcolor[HTML]{66A797}75 & \cellcolor[HTML]{5FA39A}77 & \cellcolor[HTML]{4B99A3}83 & \cellcolor[HTML]{368EAD}89 & \cellcolor[HTML]{2585B5}94 & \cellcolor[HTML]{1F81B8}96 &  \\
$\zeta_2$, $S_1$ &  & \cellcolor[HTML]{E4EEC4}6 & \cellcolor[HTML]{E0ECBC}10 & \cellcolor[HTML]{DDEAB4}14 & \cellcolor[HTML]{D6E6A7}21 & \cellcolor[HTML]{D2E39D}26 & \cellcolor[HTML]{CDE093}31 & \cellcolor[HTML]{CBDE8E}34 & \cellcolor[HTML]{C6DB84}39 & \cellcolor[HTML]{BED672}48 & \cellcolor[HTML]{ADCD76}54 & \cellcolor[HTML]{99C27F}60 & \cellcolor[HTML]{8BBB85}64 & \cellcolor[HTML]{7AB28D}69 & \cellcolor[HTML]{69A995}74 & \cellcolor[HTML]{559E9F}80 & \cellcolor[HTML]{3D91AA}87 & \cellcolor[HTML]{2986B3}93 & \cellcolor[HTML]{1F81B8}96 & \cellcolor[HTML]{147BBD}99 \\
$\zeta_2$, $S_2$ &  & \cellcolor[HTML]{E3EEC2}7 & \cellcolor[HTML]{E1ECBE}9 & \cellcolor[HTML]{DFEBB8}12 & \cellcolor[HTML]{D8E7AB}19 & \cellcolor[HTML]{D5E4A3}23 & \cellcolor[HTML]{D2E39D}26 & \cellcolor[HTML]{CBDF8F}33 & \cellcolor[HTML]{C8DD88}37 & \cellcolor[HTML]{C1D878}45 & \cellcolor[HTML]{B4D172}52 & \cellcolor[HTML]{A6CA79}56 & \cellcolor[HTML]{9CC47D}59 & \cellcolor[HTML]{81B68A}67 & \cellcolor[HTML]{70AD92}72 & \cellcolor[HTML]{5CA29B}78 & \cellcolor[HTML]{4193A8}86 & \cellcolor[HTML]{308AB0}91 & \cellcolor[HTML]{2986B3}93 & \cellcolor[HTML]{1B7FB9}97 \\
$\zeta_3$, $S_1$ &  &  &  &  &  &  &  & \cellcolor[HTML]{C8DD88}37 & \cellcolor[HTML]{C2D97C}43 & \cellcolor[HTML]{BED672}48 & \cellcolor[HTML]{B1CF74}53 & \cellcolor[HTML]{A0C67C}58 &  &  &  &  &  &  &  &  \\
$\zeta_3$, $S_2$ &  &  &  &  &  &  &  & \cellcolor[HTML]{C1D878}45 & \cellcolor[HTML]{C4DA80}41 & \cellcolor[HTML]{C0D776}46 & \cellcolor[HTML]{B7D371}51 & \cellcolor[HTML]{B4D172}52 &  &  &  &  &  &  &  &  \\
$\zeta_4$, $S_1$ & \cellcolor[HTML]{E9F1CE}1 & \cellcolor[HTML]{E4EEC4}6 &  &  &  &  &  &  &  &  &  &  &  &  &  &  &  &  &  &  \\
$\zeta_4$, $S_2$ & \cellcolor[HTML]{E9F1CF}0 & \cellcolor[HTML]{E9F1CE}1 &  &  &  &  &  &  &  &  &  &  &  &  &  &  &  &  &  & \\\bottomrule
\end{tabular}
\end{table}

\section{Use for Intermodal Trip Planning}\label{sec:app}

Reliable predictions of shared-vehicle availability are a foundational requirement for future intermodal trip planning. Without probabilistic information on expected availability at transfer points, routing engines cannot construct robust intermodal chains involving shared modes; they must either exclude potentially attractive connections or risk generating infeasible recommendations. The proposed prediction framework addresses this limitation by providing structured probability distributions instead of binary availability assumptions.

\begin{figure}[b]
    \centering
    \includegraphics[width=0.5\linewidth]{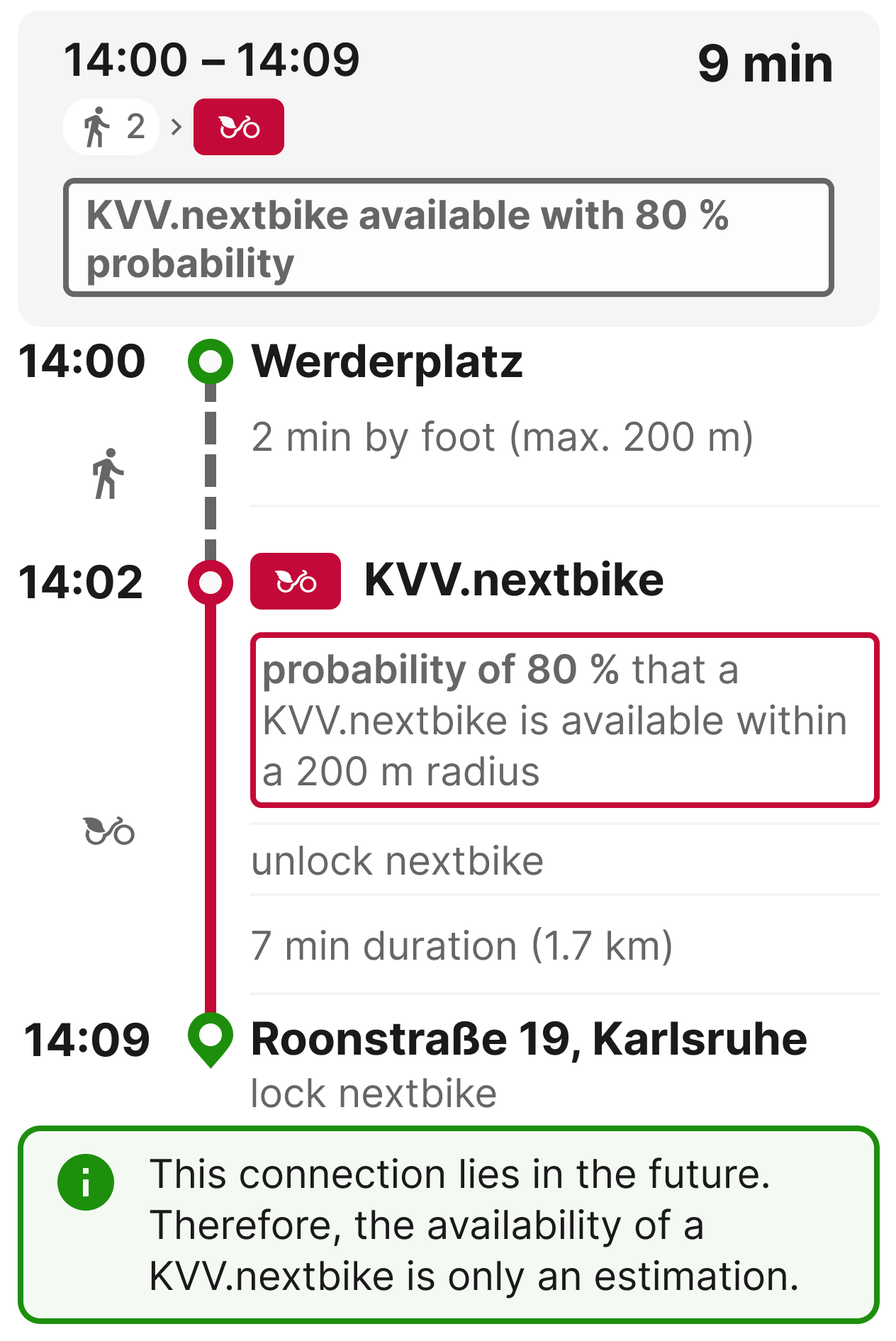}
    \caption{Prototype UI illustrating probability-based availability information and explicit communication of prediction uncertainty for intermodal connections.}
    \label{fig:prediction-in-connection}
\end{figure}

These probabilistic signals enable several capabilities essential for intermodal routing: reliability-aware path selection prioritizing transfer options with high expected availability, uncertainty-adaptive alternatives that activate fallback segments when probabilities decline, and improved alignment between routing decisions and fleet dynamics, reducing variance in transfer feasibility and enabling more stable intermodal trip recommendations.

User-facing communication of uncertainty is equally critical. Early interface designs used symbolic or iconic indicators to visualize predicted availability, but user tests showed that such abstractions were frequently misinterpreted. Numerical representations, explicit probabilities or structured numeric ranges, were consistently preferred and provided users with a more accurate mental model of predicted availability, as shown in \cref{fig:prediction-in-connection}. To further contextualize uncertainty, the prototype included an explicit explanatory statement (``This connection lies in the future; therefore, the availability is only an estimation.''), which supported transparent interpretation of prediction-based route information.

\section{Standardization \& Reference Implementation}\label{sec:standardization}

For the integration of availability predictions into established routing engines such as OpenTripPlanner, prediction results must be representable within open and interoperable mobility data standards. Intermodal routing systems rely on standardized data feeds to consume real-time and static information from heterogeneous providers. Consequently, probabilistic forecasts must be encoded in a machine-readable format that is compatible with existing routing infrastructures.

For MaaS, the de facto standard is the aforementioned GBFS (General Bikeshare Feed Specification). Previously, GBFS only supported the representation of current fleet states (e.g., number of available vehicles or docks) and did not provide any mechanism to describe future availability or reservations. This limitation prevented the systematic integration of prediction-based information into standard routing software.

During the project, the developed concept was presented to the standardization body MobilityData, and the need for representing predicted or future vehicle availability was discussed within the GBFS community. As a result of this process, an extension to GBFS was proposed that introduces support for future-oriented availability information. This extension was incorporated into the Release Candidate of GBFS version~3.1 in May~2025 in the form of the new \texttt{vehicle\_availability.json} feed.


Building on this standardization effort, the project consortium is currently developing a reference implementation for the carsharing use case within the KVV.regiomove platform. The reference implementation is intended to support the official adoption of the standard extension and to facilitate its practical deployment by mobility service providers in spring~2026.

\section{Acceptance Study}\label{sec:study}

\begin{table*}[b]
\footnotesize
\caption{Explored scenarios in the choice experiment of the study based on \cref{fig:study-city-example}. Five different trip length compositions were shown, each with two variants for predicted availability probabilities of the shared vehicle at the intermodal switch point. The intermodal option was consistently either the second-highest or highest-ranked option, even at low or moderate availability probabilities.}
\label{tab:survey-1}
\begin{tabularx}{\linewidth}{r|rrr|r|rr|rr|c|CC}
\toprule
    &     \multicolumn{3}{s|}{\tabxFontSize \textbf{A/B} (intermodal/fallback)}                                                            &    own bike                            & \multicolumn{2}{s|}{\tabxFontSize \textbf{E} (long tram)}            & \multicolumn{2}{s|}{\tabxFontSize \textbf{C} (tram)}            &               variants of                                     & \multicolumn{2}{s}{\tabxFontSize study ranking of options}\\
sc. & bike & $\Sigma$ \textbf{A}  & $\Sigma$   \textbf{B}            & $\Sigma$ \textbf{D}                   & walk & $\Sigma$ \textbf{E}              & walk & $\Sigma$  \textbf{C}                  & avail. prob.                   & highest ranked                & intermodal rank                 \\\midrule
1   &\textbf{5 min}& \cellcolor[HTML]{DAE8AF}\textbf{14 min} & \cellcolor[HTML]{D0E199}24 min & \cellcolor[HTML]{D9E7AB}16 min & 3 min  & \cellcolor[HTML]{D3E39F}21 min & 8 min  & \cellcolor[HTML]{D6E5A6}18 min   & \cellcolor[HTML]{328BAF}80\%, 90\%& \cellcolor[HTML]{BCD56F}own bike (42\%)    & \cellcolor[HTML]{BCD56F}2$^{\text{nd}}$ (24\%) \\
2   &\textbf{10 min}& \cellcolor[HTML]{CADE8D}\textbf{29 min} & \cellcolor[HTML]{A0C67C}49 min & \cellcolor[HTML]{C6DC85}33 min & 6 min  & \cellcolor[HTML]{B4D172}44 min & 15 min & \cellcolor[HTML]{C1D879}38 min & \cellcolor[HTML]{368DAD}80\%, 90\%& \cellcolor[HTML]{E9F1CF}\textbf{intermodal (33\%)} & \cellcolor[HTML]{E9F1CF}        \\
3   &\textbf{5 min}& \cellcolor[HTML]{B4D172}\textbf{44 min} & \cellcolor[HTML]{8DBC85}54 min & \cellcolor[HTML]{95C181}52 min & 3 min  & \cellcolor[HTML]{6EAC93}62 min & 8 min  & \cellcolor[HTML]{8BBB85}54 min & \cellcolor[HTML]{D3E4A1}20\%, 30\%& \cellcolor[HTML]{BCD56F}short tram (45\%)       & \cellcolor[HTML]{BCD56F}2$^{\text{nd}}$ (25\%) \\
4   &\textbf{10 min}& \cellcolor[HTML]{A0C67C}\textbf{49 min} & \cellcolor[HTML]{519CA1}69 min & \cellcolor[HTML]{81B68A}57 min & 6 min  & \cellcolor[HTML]{63A598}65 min & 15 min & \cellcolor[HTML]{6DAB93}62 min  &  \cellcolor[HTML]{81B58A}60\%, 70\%& \cellcolor[HTML]{E9F1CF}\textbf{intermodal (32\%)} & \cellcolor[HTML]{E9F1CF}        \\
5   &\textbf{15 min}& \cellcolor[HTML]{8DBC85}\textbf{54 min} & \cellcolor[HTML]{147BBD}84 min & \cellcolor[HTML]{6DAB93}62 min & 9 min  & \cellcolor[HTML]{569F9E}68 min & 23 min & \cellcolor[HTML]{4F9BA1}69 min  &  \cellcolor[HTML]{509BA1}70\%, 80\%& \cellcolor[HTML]{BCD56F}long tram (35\%)   & \cellcolor[HTML]{BCD56F}2$^{\text{nd}}$ (33\%)\\\bottomrule
\end{tabularx}
\end{table*}

\begin{figure}[t]
    \includegraphics[width=\linewidth]{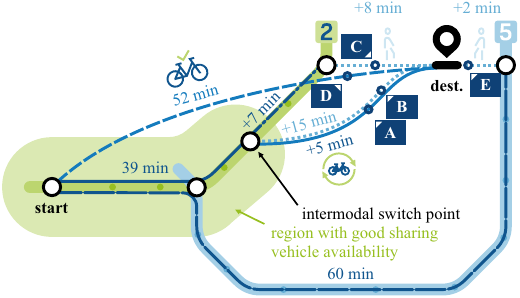}
    \caption{Example configuration for the survey scenarios from which the given route combinations in the intermodal planning in \cref{tab:survey-1} were drawn. Two simulated traffic network topologies were varied, as well as the scales / durations of the trips. The intermodal option (\textbf{A}) was always the \emph{fastest} option (otherwise it would not have been recommended at all), but always included uncertainty about whether the vehicle would be available, or whether the respondent would have to walk the last leg of the trip (\textbf{B}) as a ``fallback''. Other options offered better \emph{reliability} (such as using the own bike for the entire trip (\textbf{D}), and possibly \emph{comfort}, such as taking a long tram journey that ends very close to the destination (\textbf{E}).}
    \label{fig:study-city}
\end{figure}

\begin{figure}[t]
    \includegraphics[width=\linewidth]{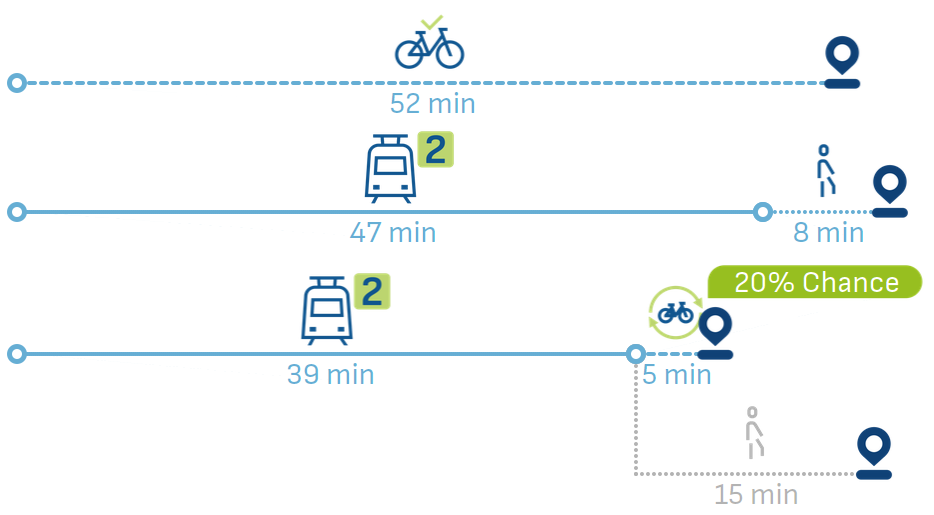}
    \caption{Three out of five specific options presented to respondents in the survey, based on the scenario in \cref{fig:study-city} (\textbf{A}/\textbf{B}, \textbf{D}, \textbf{E}). The availability probability for this scenario was presented at the very low value of $p = 20\%$ as the scenario included a very low disadvantage of only 2 minutes longer trip time (compared to using the own bike) if the shared bike was unavailable, and a notable advantage of 13 minutes if it was available. The study showed that even such low probability scenarios were highly accepted among respondents.}
    \label{fig:study-city-example}
\end{figure}

\begin{figure}[t]
    \begin{subfigure}{\linewidth}
    \centering
    \includegraphics[]{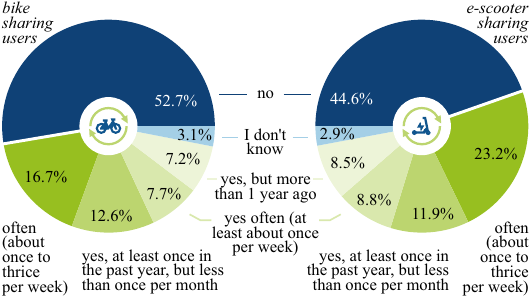}
    \caption{Have you ever, along a single trip, combined your sharing service with another means of transportation?}
    \label{fig:survey-results-have-you-ever}
    \end{subfigure}\bigskip

    \begin{subfigure}{\linewidth}
    \centering
    \includegraphics[]{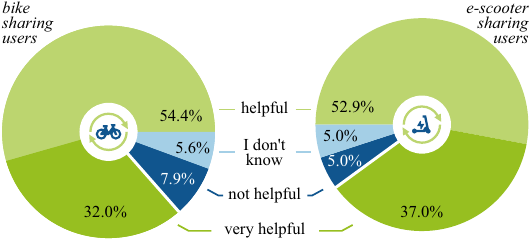}
    \caption{How helpful do you consider this prediction feature?}
    \label{fig:survey-results-how-helpful}
    \end{subfigure}\medskip
    
    \caption{Survey results on intermodal activities and acceptance of the prediction feature across users of bike sharing vs. e-scooter sharing.}
    \label{fig:survey-results}
\end{figure}

\begin{figure}
    \begin{subfigure}{\linewidth}
    \centering
    \includegraphics[]{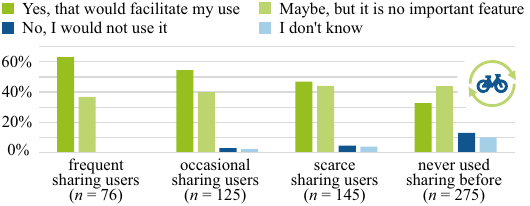}
    \caption{How helpful do you consider this prediction feature? [bike sharing]}
    \end{subfigure}\bigskip

    \begin{subfigure}{\linewidth}
    \centering
    \includegraphics[]{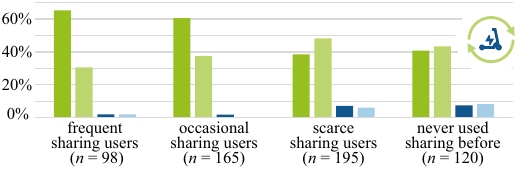}
    \caption{How helpful do you consider this prediction feature? [e-scooter sharing]}
    \end{subfigure}\medskip
    
    \caption{Survey results on intermodal activities and acceptance of the prediction feature across users of bike sharing vs. e-scooter sharing.}
    \label{fig:survey-results-2}
\end{figure}

To evaluate the impact of ML predictions in intermodal trip planning onto the use and acceptance of intermodal mobility options, and to understand the effects that govern these parameters, an online survey of $n = 1\,199$ participants from Germany was conducted between March and June 2025, recruited through an access panel. Respondents were only included when they had previously used bike or e-scooter sharing, or at least considered it, to assure that respondents were generally open to, and familiar with the basic mechanisms of shared mobility. The sample was mixed concerning age, gender and place of residence. Respondents were distinguished by their primary shared means of transportation, namely bike ($n = 621$) or e-scooter ($n = 578$). Subsequently, the questionnaire presented all intermodal applications from the perspective of this respective means of transportation. For example, practical routing examples for respondents who primarily used e-scooter sharing referenced e-scooters in the questions. In both groups, around 50\% had not used \emph{intermodal} mobility before (cf. \cref{fig:survey-results-have-you-ever}). 

The survey included questions concerning general mobility behavior, usage of sharing mobility, and intermodal mobility behavior, followed by an introduction to the developed predictive intermodal planning. Respondents were presented with computer-generated scenarios for trips including intermodal routing options, as shown in \cref{tab:survey-1}. Trip and leg times were based on a computer model of traffic topography (cf. \cref{fig:study-city}) across different overall durations. Options (as shown in \cref{fig:study-city-example}) included the exclusive use of own transport modes (e.g., an own bike), the exclusive use of trams plus short walking times, or the use of a predicted intermodal option, such that the first leg of the trip used a tram to reach the vicinity of the destination, and the second leg of the trip used a shared mobility vehicle whose availability was only predicted with a given probability $p$. This probability was chosen such that it always corresponded (rounded to within 10\%) to an \emph{expected time gain} of $\pm$ 0 minutes: Scenarios that included a low time disadvantage when the sharing vehicle was unavailable (such as \cref{fig:study-city,fig:study-city-example}) received a low $p$ (down to 20\%); scenarios that included a high time disadvantage received a higher $p$ (up to 90\%). This was to eliminate all trivial or obvious considerations and reveal underlying individual preferences.

A total of five basic scales were evaluated, ranging from 16 to 62 minutes traveling time on the own bike (option \textbf{D} in \cref{fig:study-city}), divided into two variations for the intermodal option (\textbf{A}/\textbf{B}) and two probability values $p$, (rounded up or down to the next $10\%$ w.r.t. exactly zero expected time gain).

Findings of this experiment (\cref{tab:survey-1}) revealed a high stated acceptance of the intermodal option: The intermodal option was the most chosen (40\%) or second most chosen (60\%) option across all scenarios, even those with very low probabilities of 20\% or 30\% chance of finding a shared vehicle.

After respondents were familiarized with the principles of the ML-based prediction and intermodal routing, additional questions addressed considerations in the choice of intermodal options and acceptance of the developed system. \cref{fig:survey-results-how-helpful} shows responses indicating that the vast majority of users found the developed feature ``helpful'' or ``very helpful''. \cref{fig:survey-results-2} differentiates the impact on usage of intermodal mobility. It shows that the prediction feature is valued particularly by users with greater experience in shared mobility services. More than 60\% of frequent shared-mobility users report that the developed solution would facilitate their use of these mobility options, while an additional 30 to 35\% state that it might be helpful. But also around  $\nicefrac{1}{3}$ of respondents who had never used shared mobility before find this feature attractive. Results indicate a slightly higher acceptance among e-scooter users, possibly due to a more flexible use. Overall, the results indicate a high acceptance of the developed feature. Notably, frequent users evaluate the feature most positively, suggesting perceived potential to facilitate everyday mobility use.  However, it must be noted that these findings rest on self-reported assessments, and thus reflect stated intention rather than observed behavior. They do not replace a real-world and long-term practical experiment with the system.


\section{Conclusions and Outlook}\label{sec:conclusions}

The results show that machine learning-based predictions of intermodal availabilities are feasible and scalable, that they can provide a significant contribution to increasing reliability and reducing complexity in intermodal trip planning, and through this, support the active use of intermodal mobility options.

A survey over $n = 1\,199$ persons showed that acceptance for leveraging predicted availabilities in intermodal routing is high, and intermodal options would be selected even for cases in which availability probabilities are low -- provided that the fallback alternative (walking the final leg of the trip, if the sharing vehicle turns out to be unavailable) is not too inconvenient. This indicates strong support for intermodal mobility even under realistic, non-ideal scenarios. The survey shows that intermodal trip planning would not only notably facilitate intermodal mobility for more than 60\% of the frequent users, but also for around $\nicefrac{1}{3}$ of people who have never used intermodal mobility before. A vast majority of above 80\% of respondents considers such a prediction feature as ``helpful'' or ``very helpful''.

\subsection*{Outlook}

The results presented here relate to a specific set of MaaS options (namely shared bikes and e-scooters) and a specific geographic region, the vicinity of Karlsruhe, Germany. While the mathematical models were specifically designed to generalize well and avoid highly use case-specific assumptions, it is thus far unvalidated and unknown to what extent the findings generalize towards extended use cases and other geographic regions. Aspects of HMI and acceptance, as well as the use of mobility options, vary significantly across regions. Study results also indicate a slight but notable difference between users of bike sharing and e-scooter sharing.

This underlines the need to extend the evaluation to long-term, real-world trials on a wider range of MaaS options, specifically including car sharing and/or ride sharing, and more importantly, other geographic regions, both covering different countries, urban regions of different sizes, and different mobility cultures and pricing models. This development is also consequential from the perspective of the extension of the GBFS standard, for which practical implementations must be established to evaluate and demonstrate the usefulness. 

\bibliographystyle{IEEEtran}
\bibliography{IEEEabrv,bibliography}

@inproceedings{cirecsan2015multi,
  title={Multi-column deep neural networks for offline handwritten Chinese character classification},
  author={Cire{\c{s}}an, Dan and Meier, Ueli},
  booktitle={2015 international joint conference on neural networks (IJCNN)},
  year={2015},
  organization={IEEE}
}

@misc{aia,
  author       = {{European Commission}},
  title        = {{European Parliament legislative resolution of 13 March 2024 on the proposal for a Regulation of the European Parliament and of the Council Laying Down Harmonised Rules on Artificial Intelligence (Artificial Intelligence Act) and Amending Certain Union Legislative Acts (Texts Adopted, COM(2021)0206 – C9-0146/2021 – 2021/0106(COD))}},
  month        = mar,
  year         = 2024,
}

@misc{gdpr,
  author       = {{European Union}},
  title        = {{Regulation (EU) 2016/679 of the European Parliament and of the Council of 27 April 2016 on the protection of natural persons with regard to the processing of personal data and on the free movement of such data, and repealing Directive 95/46/EC (General Data Protection Regulation, GDPR)}},
  month        = apr,
  year         = 2016,
}

@inproceedings{singhvi2015predicting,
  title={Predicting Bike Usage for New York City's Bike Sharing System.},
  author={Singhvi, Divya and Singhvi, Somya and Frazier, Peter I and Henderson, Shane G and O'Mahony, Eoin and Shmoys, David B and Woodard, Dawn B},
  booktitle={AAAI Workshop: Computational Sustainability},
  pages={1--5},
  year={2015}
}

@article{pan2019predicting,
  title={Predicting bike sharing demand using recurrent neural networks},
  author={Pan, Yan and Zheng, Ray Chen and Zhang, Jiaxi and Yao, Xin},
  journal={Procedia computer science},
  volume={147},
  pages={562--566},
  year={2019},
  publisher={Elsevier}
}

@article{jiang2022bike,
  title={Bike sharing usage prediction with deep learning: A survey},
  author={Jiang, Weiwei},
  journal={Neural Computing and Applications},
  volume={34},
  number={18},
  year={2022},
  publisher={Springer}
}

@article{tekouabou2021intelligent,
  title={Intelligent management of bike sharing in smart cities using machine learning and Internet of Things},
  author={Tekouabou, Stephane Cedric Koumetio and others},
  journal={Sustainable Cities and Society},
  volume={67},
  pages={102702},
  year={2021},
  publisher={Elsevier}
}

@article{yi2019rebalancing,
  title={A rebalancing strategy for the imbalance problem in bike-sharing systems},
  author={Yi, Peiyu and others},
  journal={Energies},
  volume={12},
  number={13},
  pages={2578},
  year={2019},
  publisher={MDPI}
}

@article{cao2020analysis,
  title={Analysis of the spatiotemporal riding modes of dockless shared bicycles based on tensor decomposition},
  author={Cao, Min and Huang, Mengxue and Ma, Shangjing and L{\"u}, Guonian and Chen, Min},
  journal={International Journal of Geographical Information Science},
  volume={34},
  number={11},
  pages={2225--2242},
  year={2020},
  publisher={Taylor \& Francis}
}

@book{deboor2001applied,
    author = {De Boor, Carl},
    title = {A practical guide to splines},
    publisher = {Springer},
    year = {2001},
    series = {Applied mathematical sciences},
    address = {New York},
    edition = {Rev. ed., 1. hardcover print.},
    pages = {89--90}
}

@article{10.1214/aos/1176342360,
author = {Thomas S. Ferguson},
title = {{A Bayesian Analysis of Some Nonparametric Problems}},
volume = {1},
journal = {The Annals of Statistics},
number = {2},
publisher = {Institute of Mathematical Statistics},
pages = {209 -- 230},
year = {1973},
doi = {10.1214/aos/1176342360},
URL = {https://doi.org/10.1214/aos/1176342360}
}

@article{crainic2007intermodal,
  title={Intermodal transportation},
  author={Crainic, Teodor Gabriel and Kim, Kap Hwan},
  journal={Handbooks in operations research and management science},
  volume={14},
  year={2007},
  publisher={Elsevier}
}

@article{tzamourani2023exploring,
  title={Exploring the social acceptance of transforming urban arterials to multimodal corridors. The case of Panepistimiou Avenue in Athens},
  author={Tzamourani, Eleni and others},
  journal={International Journal of Sustainable Transportation},
  volume={17},
  number={4},
  pages={333--347},
  year={2023},
  publisher={Taylor \& Francis}
}

@article{monios2015using,
  title={Using a “virtual joint venture” to facilitate the adoption of intermodal transport},
  author={Monios, Jason and Bergqvist, Rickard},
  journal={Supply Chain Management: An International Journal},
  volume={20},
  number={5},
  pages={534--548},
  year={2015},
  publisher={Emerald Group Publishing Limited}
}

@article{luo2016revenue,
  title={Revenue management for intermodal transportation: the role of dynamic forecasting},
  author={Luo, Ting and Gao, Long and Ak{\c{c}}ay, Yal{\c{c}}{\i}n},
  journal={Production and Operations Management},
  volume={25},
  number={10},
  pages={1658--1672},
  year={2016},
  publisher={SAGE Publications Sage CA: Los Angeles, CA}
}

@article{vural2020can,
  title={Can digitalization mitigate barriers to intermodal transport? An exploratory study},
  author={Vural, Ceren Altunta{\c{s}} and Roso, Violeta and Halld{\'o}rsson, {\'A}rni and St{\aa}hle, Gabriella and Yaruta, Marina},
  journal={Research in Transportation Business \& Management},
  volume={37},
  pages={100525},
  year={2020},
  publisher={Elsevier}
}

@inproceedings{stoilova2017study,
  title={Study of criteria for evaluation of transportation with intermodal transport},
  author={Stoilova, Svetla and Kunchev, Lilo and others},
  booktitle={Proceedings of the 16th International Scientific Conference Engineering for Rural Development, Jelgava, Latvia},
  pages={24--26},
  year={2017}
}

@article{friedrich2017modeling,
  title={Modeling intermodal networks with public transport and vehicle sharing systems},
  author={Friedrich, Markus and Noekel, Klaus},
  journal={EURO Journal on Transportation and Logistics},
  volume={6},
  number={3},
  pages={271--288},
  year={2017},
  publisher={Springer}
}

@article{willing2017intermodal,
  title={Intermodal mobility},
  author={Willing, Christoph and Brandt, Tobias and Neumann, Dirk},
  journal={Business \& Information Systems Engineering},
  volume={59},
  number={3},
  pages={173--179},
  year={2017},
  publisher={Springer}
}

@article{bkak2024effect,
  title={Effect of beliefs and attitudes on public transport users’ choices. The moderating role of perceived intermodal connectivity},
  author={Bak, Monika and Borkowski, Przemys{\l}aw and Suchanek, Micha{\l}},
  journal={Transport Policy},
  volume={159},
  pages={120--129},
  year={2024},
  publisher={Elsevier}
}

@article{gebhardt2016intermodal,
  title={Intermodal urban mobility: users, uses, and use cases},
  author={Gebhardt, Laura and Krajzewicz, Daniel and Oostendorp, Rebekka and Goletz, Mirko and Greger, Konstantin and Kl{\"o}tzke, Matthias and Wagner, Peter and Heinrichs, Dirk},
  journal={Transportation Research Procedia},
  volume={14},
  pages={1183--1192},
  year={2016},
  publisher={Elsevier}
}

@article{dacko2014upgrading,
  title={Upgrading the city: Enabling intermodal travel behaviour},
  author={Dacko, Scott G and Spalteholz, Carolin},
  journal={Technological Forecasting and Social Change},
  volume={89},
  pages={222--235},
  year={2014},
  publisher={Elsevier}
}

\end{document}